\documentclass[letterpaper]{article}
\usepackage[preprint]{aaai2027}
\usepackage[hyphens]{url}
\usepackage{graphicx}
\usepackage{natbib}
\usepackage{caption}
\usepackage[utf8]{inputenc}
\usepackage[T1]{fontenc}
\usepackage{booktabs}
\usepackage{amsfonts}
\usepackage{amsmath}
\usepackage{xcolor}
\usepackage{multirow}

\title{PanoOVM: Open-Vocabulary Object-Centric 3D Mapping from Sparse 360° RGB-D Observations}
\author{
    Jiaqi Yao, Zhongmiao Yan, Jingyi Xu,
    Songpengcheng Xia, Ling Pei\textsuperscript{*}
}
\affiliations{\textsuperscript{*}Corresponding author}

\begin{document}

\maketitle

\begin{abstract}
Open-vocabulary object-centric 3D mapping is essential for constructing flexible and queryable scene representations for robotic perception and interaction in open-world environments. Existing approaches are predominantly developed for dense pinhole RGB-D streams, in which stable object maps are obtained by aggregating highly overlapping observations. This reliance becomes problematic under sparse 360° RGB-D acquisition, where individual equirectangular frames provide broad scene coverage but limited inter-frame overlap. We propose PanoOVM, an open-vocabulary object-centric 3D mapping framework for sparse 360° RGB-D perception. The framework first generates object proposals from equirectangular RGB-D observations and subsequently incorporates them into an object-level map through a two-stage association and update strategy guided by geometric compatibility and multimodal semantic evidence. By reducing dependence on dense temporal redundancy, it maintains object-level consistency across sparsely sampled panoramic views. Experiments on public datasets demonstrate competitive mapping performance with substantially fewer observations, while improving semantic ranking quality in large-scale scenes. These results highlight the potential of sparse 360° RGB-D perception for efficient open-vocabulary object-centric 3D mapping.
\end{abstract}

\section{Introduction}
In embodied intelligence and 3D scene understanding, open-vocabulary object-level semantic maps are fundamental for representing object instances as persistent and language-queryable 3D entities. Such representations provide a structured interface for downstream embodied tasks, including object-goal navigation, embodied question answering, and spatial reasoning in interactive environments~\cite{ramakrishnan2022poni,azuma2022scanqa,huang2023vlmaps}. Unlike scene parsing methods that produce pixel-level labels or single-view recognition outputs, open-vocabulary object-level mapping must recognize categories beyond the training label space while maintaining object identity and persistence over time. Recent advances in vision-language models provide transferable language-conditioned semantics for recognition, grounding, and segmentation beyond fixed category sets, making it increasingly feasible to transfer open-vocabulary semantics from 2D images to 3D maps~\cite{zhang2024_3dvlp}. Nevertheless, constructing stable object-level representations in complex environments remains challenging, especially when observations provide incomplete or inconsistent evidence across views.

Most existing open-vocabulary object-level mapping methods address this challenge using dense perspective image streams with sufficient adjacent-view overlap for temporal aggregation. ConceptGraphs~\cite{gu2024conceptgraphs} associates region-level observations with open-vocabulary semantics, while HOV-SG~\cite{werby2024hierarchical} and DualMap~\cite{jiang2025dualmap} construct object-level maps through proposal aggregation and 3D association. Despite differing in semantic extraction and map construction, these methods rely on dense inputs and strong cross-view consistency to mitigate segmentation fragmentation and semantic ambiguity.

Sparse panoramic RGB-D observations, which have been explored for efficient geometric scene reconstruction, provide a practical alternative for efficient scene scanning~\cite{yan2025recon360,yao2025geogs360,wu2024vio360,chen2025splatter360,li2022omnifusion,lu2024panonerf}. Compared with a standard perspective frame, a panoramic RGB-D frame represented in equirectangular projection (ERP) covers a substantially wider field of view, allowing each viewpoint to observe more of an indoor scene and reducing the number of frames needed for scene coverage. However, using fewer frames weakens the effective overlap between viewpoints, making temporal aggregation less reliable than in dense perspective streams. ERP images further introduce latitude-dependent distortion, seam-induced truncation, and local scale variation, which alter the appearance and spatial support of objects across views. As a result, sparse panoramic mapping cannot rely primarily on repeated temporal confirmation. Its central challenge instead lies in maintaining object-level consistency from partial and weakly overlapping evidence.

In this work, we study open-vocabulary object-level 3D mapping from sparse panoramic RGB-D observations and propose an ERP-based framework tailored to this setting. The framework addresses this challenge through panoramic segment construction and sparse-aware object maintenance. For segment construction, concept-prompted instance segmentation generates object candidates from ERP inputs, while category-agnostic proposals complement missed instances. The resulting masks are lifted into structured 3D segment observations containing geometric and semantic evidence for association. For object maintenance, reliable correspondences are first identified using geometric overlap, while unresolved segments are handled through spatially constrained semantic selection. Segments associated at either stage update existing map objects, whereas segments rejected by both stages initialize new objects. This design reduces reliance on dense temporal redundancy and supports stable object-level mapping under sparse panoramic observations.

Experiments on Replica~\cite{Replica_Straub2019}, HM3D~\cite{hm3d_Yadav_2023_CVPR} and Matterport3D (M3D)~\cite{chang2017matterport3d} show that the proposed framework improves semantic mapping and object-level retrieval under sparse panoramic sampling while using substantially fewer observations. The results further show that the two-stage association strategy improves the reliability of object construction, especially in larger HM3D scenes where object-level consistency is harder to maintain. These findings indicate that sparse panoramic observations should not be treated as simple wide-field substitutes for dense perspective streams. Effective open-vocabulary object-level mapping in this setting requires both ERP-aware segment construction and sparse-aware object maintenance, which jointly convert panoramic masks into persistent object-level map entities.

Our main contributions are summarized below.
\begin{itemize}
    \item We present an ERP-based pipeline for open-vocabulary object-level 3D mapping from sparse panoramic RGB-D observations, constructing structured 3D segment observations through vision-language perception and panoramic geometric lifting.
    \item We introduce a sparse-aware object maintenance strategy that combines geometry-first association with spatially constrained semantic selection, reducing reliance on repeated confirmation from highly overlapping views.
    \item We evaluate PanoOVM and ERP-adapted existing frameworks on public datasets. Qualitative and quantitative results demonstrate stronger semantic mapping, improved object-level retrieval, and more reliable object maps under sparse panoramic observations.
\end{itemize}
\begin{figure*}[t]
    \centering
    \includegraphics[width=\textwidth]{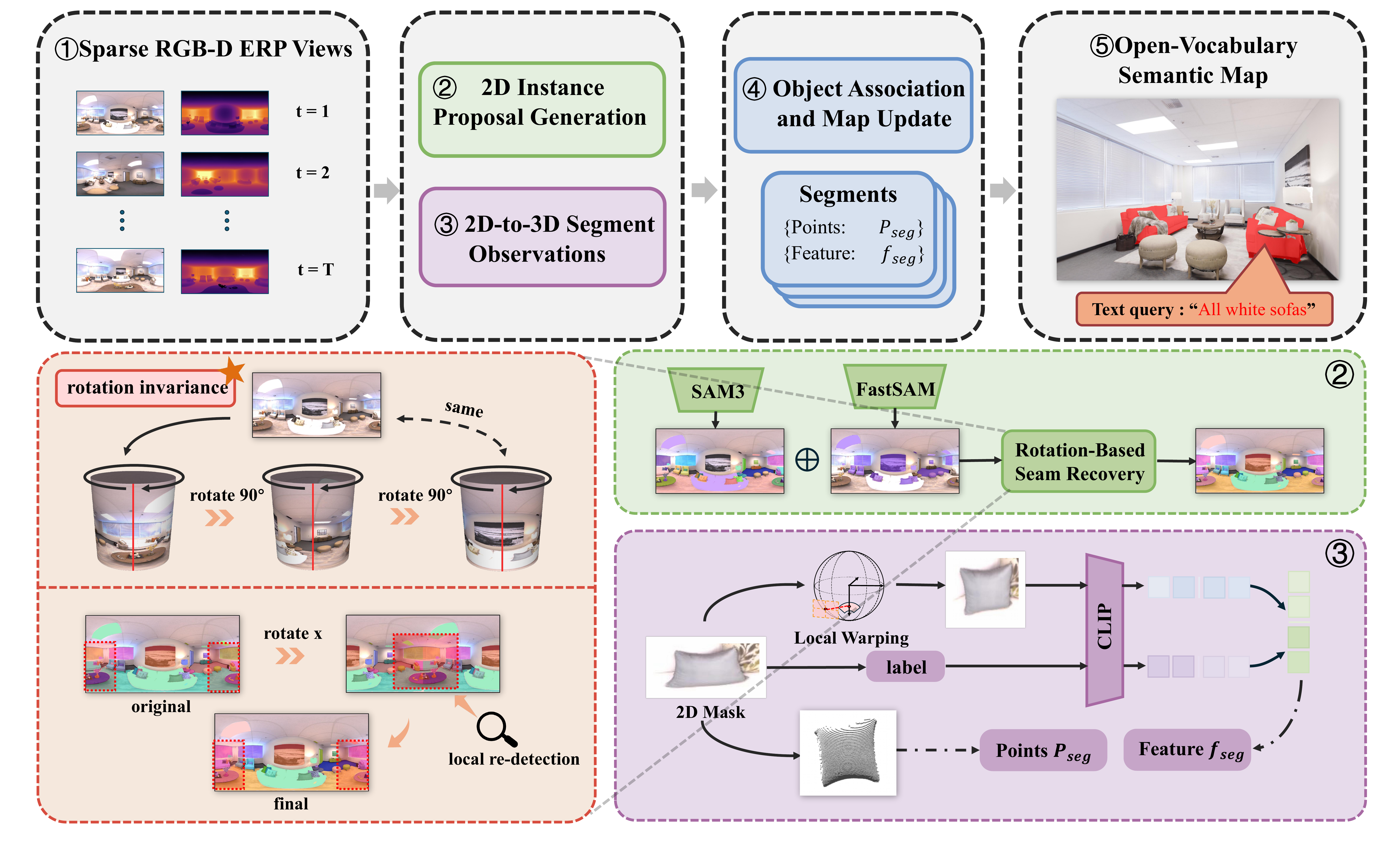}
    \caption{
Overview of the framework.
Given sparse RGB-D ERP views, the method generates 2D instance proposals with rotation-based seam recovery, then lifts them into 2D-to-3D segment observations containing 3D points, CLIP features.
These observations support object association and map update to construct an open-vocabulary semantic map.
    }
    \label{fig:pipeline}
\end{figure*}
\section{Related Work}
\subsection{Open-Vocabulary Semantic Mapping}
Constructing semantic maps that generalize beyond predefined categories remains a central challenge in embodied intelligence and 3D scene understanding. Traditional methods~\cite{hughes2022hydra,mccormac2017semanticfusion,mccormac2018fusion++,rosinol2020kimera} often rely on closed-set detectors such as YOLO~\cite{redmon2016yolo}, and are therefore constrained by the training label space. With rapid progress in vision-language models~\cite{vasu2024mobileclip,radford2021clip,zhai2023sigmoid}, recent studies increasingly explore open-vocabulary mapping. Existing methods mainly differ in how object-level semantics are obtained. Some methods predict category labels using recognition or grounding models and associate them with detected regions~\cite{gu2024conceptgraphs}. This strategy provides explicit object-level semantics, but its mapping quality remains sensitive to detection errors and grounding ambiguity. Other methods construct maps from category-agnostic region proposals and assign semantics through embedding alignment, as in HOV-SG~\cite{werby2024hierarchical} and CLIO~\cite{maggio2024clio}. These methods are more scalable, but they usually rely on dense over-segmentation and subsequent 3D merging to obtain consistent object representations, which increases computational cost and sensitivity to segmentation noise. DualMap~\cite{jiang2025dualmap} further improves this paradigm by reducing expensive inter-object merging through efficient consistency mechanisms and hybrid segmentation. OVI-MAP~\cite{Deng_2026_CVPR} decouples 3D instance mapping from open-vocabulary semantic inference. Nevertheless, most existing methods are designed for dense pinhole image streams with limited fields of view, where stable mapping is supported by highly overlapping observations across adjacent frames. This assumption is less suitable for sparse panoramic RGB-D sampling, where fewer observations cover a much wider field of view but provide weaker cross-view overlap. As a result, maintaining object-level consistency and constructing stable maps remain challenging in sparse ERP-based settings.

\subsection{Open-Vocabulary 3D Instance Segmentation}
Open-vocabulary 3D instance segmentation addresses 3D scene parsing by recovering object instances and assigning them open-vocabulary semantics. Early studies mainly learn open-vocabulary 3D representations by aligning point- or region-level features with vision-language embeddings~\cite{CLIP_Hegde_2023_ICCV,sun2025afov,zhao2025_hcma,LERF_Kerr_2023_ICCV,Jatavallabhula2023ConceptFusionRSS,zhang2024_fmov3d}. These methods establish feature alignment as a common foundation for open-vocabulary 3D understanding, but instance-level parsing requires reliable grouping or proposal mechanisms. Recent methods thus emphasize explicit instance proposal generation and refinement, together with aggregating multi-view evidence for semantic disambiguation~\cite{SAI3D_Yin_2024_CVPR,OVIR-3D_pmlr-v229-lu23a,Open3DIS_Nguyen_2024_CVPR,takmaz2023openmask3d,Details_Jung_2025_ICCV,OV3D-CG_Zhou_2025_ICCV}. Although these methods differ in proposal generation and semantic decoding, they are primarily designed to recover complete instances from reconstructed scenes or dense multi-view observations. This differs from our setting, where objects must be maintained incrementally from sparse panoramic RGB-D observations. The key challenge is therefore not exhaustive scene-level parsing but preserving object identity and object persistence under a wide field of view and weak cross-view overlap.

\subsection{Panoramic Semantic Segmentation}
Panoramic semantic segmentation differs from perspective-image segmentation because ERP images introduce latitude-dependent distortion and scale variation. Existing methods address these issues through distortion-aware modeling and panoramic architecture design~\cite{Trans4PASS_Zhang_2022_CVPR,Trans4PASS_Zhang_2024_TPAMI,cbfc_Zheng_2023_WACV,SGAT4PASS_Li_2023_IJCAI}, or by incorporating depth and multimodal cues for RGB-D panoramic parsing~\cite{Fredsnet_BerenguelBaeta_2023_ICRA,sfssmmsi_Guttikonda_2024_WACV,Li_2026_RELSF4PASS}. However, these methods primarily target dense pixel-level labeling within a predefined semantic label space. Our setting instead requires object-level observations that can be associated and updated across sparse panoramic RGB-D views. Therefore, rather than adopting a panoramic semantic segmentation backbone, we use SAM3~\cite{carion2025sam3segmentconcepts} for prompt-driven object proposal generation and complement it with FastSAM~\cite{zhao2023fast} to improve proposal coverage. This design better supports open-vocabulary generalization while providing object candidates for subsequent association and map update.
\begin{figure*}[t]
    \centering
    \includegraphics[width=\textwidth]{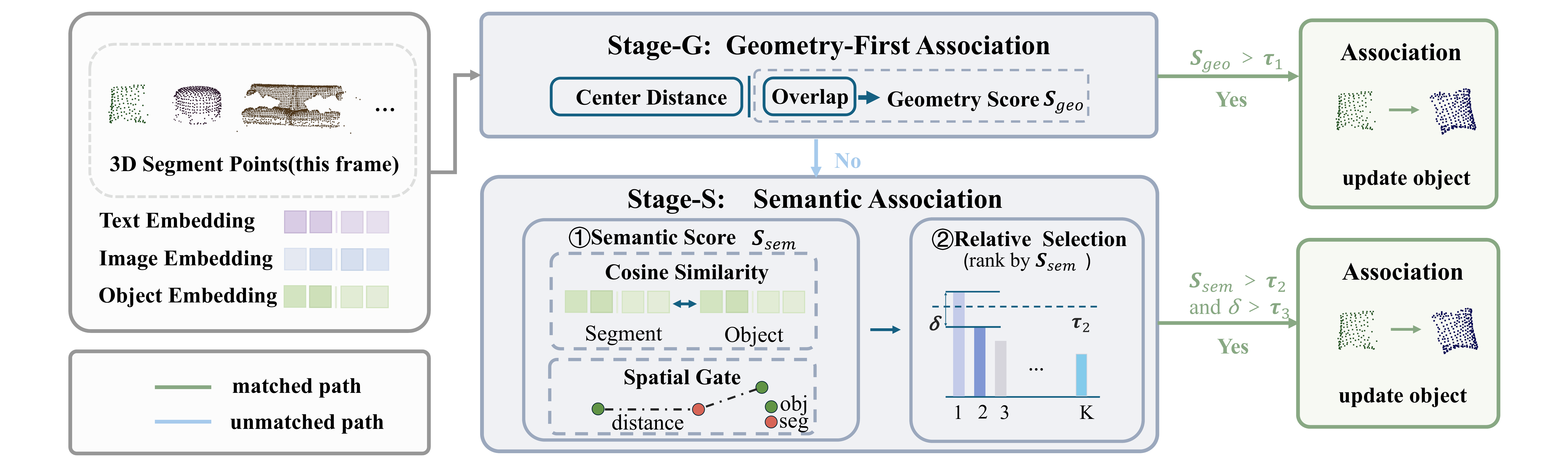}
    \caption{
    Overview of our two-stage association and update strategy. Geometry-first association identifies reliable object matches, while semantic association handles unresolved cases. 
    }
    \label{fig:association}
\end{figure*}

\begin{figure*}[t]
    \centering
    \includegraphics[width=\linewidth]{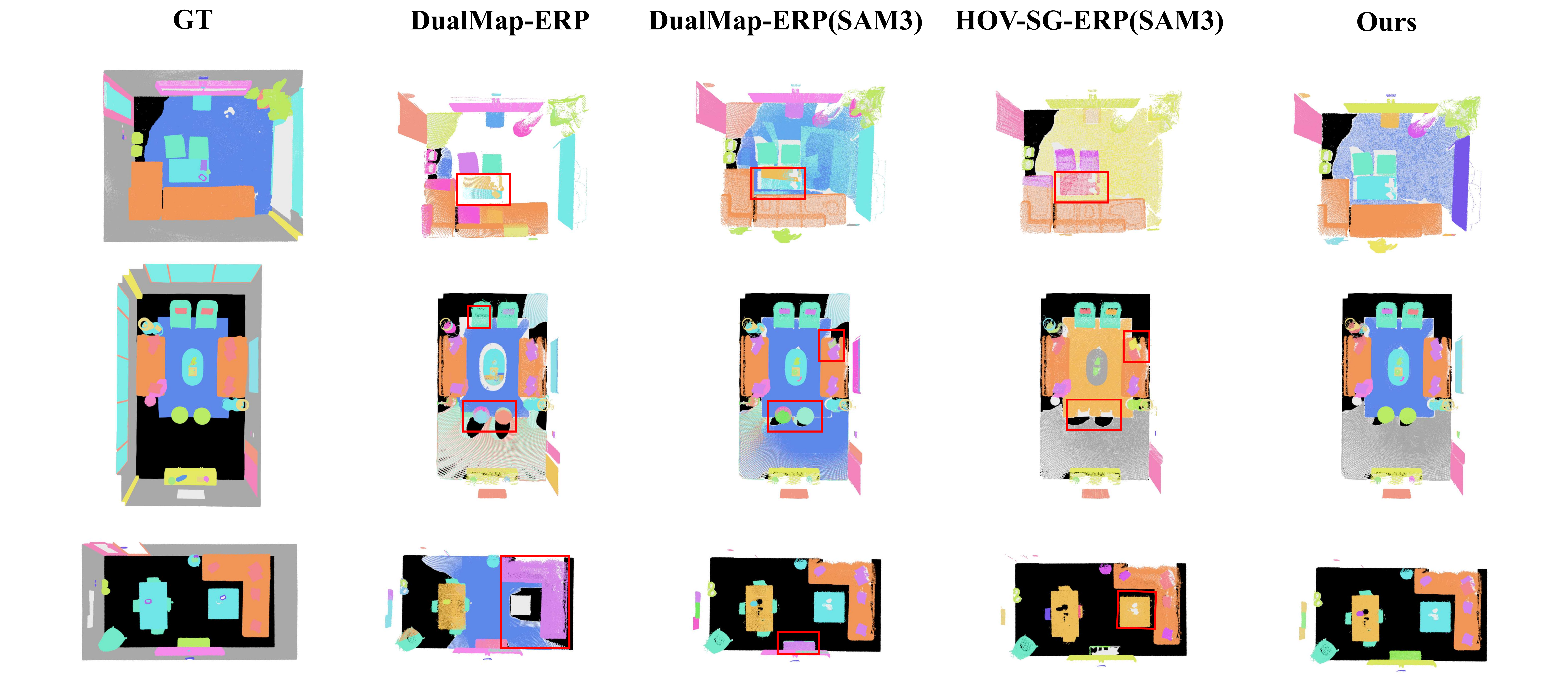}
    \caption{
    Qualitative comparison on three Replica scenes. Colors indicate semantic categories rather than instance identities. Black regions denote ground-truth floor areas. Red boxes mark representative regions where semantic predictions are less accurate.
    }
    \label{fig:replica_qualitative}
\end{figure*}
\section{Method}

As illustrated in Fig.~1, our framework is designed for two difficulties specific to sparse panoramic mapping. ERP observations provide wide scene coverage, but they distort object appearance through latitude-dependent deformation, seam truncation, and local scale variation. Sparse viewpoints further weaken cross-view overlap, making object identity difficult to maintain through temporal accumulation. We therefore decompose mapping into panoramic segment construction and segment-to-object association with map update. The first component corrects projection-induced failures before lifting ERP masks into 3D segment evidence. The second component first resolves reliable matches geometrically and then applies spatially constrained semantic selection to the remaining segments.

\subsection{Panoramic Segment Construction}\label{subsec:segment_construction}


Given a sparse panoramic RGB-D sequence $\mathcal{O}=\{O_t\}_{t=1}^{T}$, each observation $O_t=(\mathbf{I}_t,\mathbf{D}_t,\mathbf{T}_t)$ contains an ERP image $\mathbf{I}_t$, a depth map $\mathbf{D}_t$, and a camera pose $\mathbf{T}_t$. We convert each observation into structured segments that provide geometric and semantic evidence for object association.

\noindent\textbf{2D Instance Proposal Generation.}
The wide field of view of an ERP image exposes many objects at once, while sparse sampling leaves few opportunities to recover missed instances from subsequent observations. Proposal generation therefore prioritizes high recall while controlling redundant hypotheses. We use SAM3~\cite{carion2025sam3segmentconcepts} as the primary concept-guided proposal generator, driven by a fixed prompt set generated once by a large language model. Duplicates across prompts are suppressed by retaining the highest-scoring mask within each highly overlapping group. FastSAM~\cite{zhao2023fast} provides complementary proposals, of which only masks with limited overlap with the retained SAM3 set are added. The resulting proposal set improves object coverage while controlling redundancy.




\noindent\textbf{2D-to-3D Segment Observations.}
Given the 2D proposals in the current ERP frame, we lift each proposal into a structured segment observation. For the $i$-th proposal, the masked depth pixels are back-projected through the panoramic camera model and transformed into the world coordinate system using the camera pose, yielding a 3D point set $P_{\mathrm{seg}}^i$.

For semantic representation, directly using the original ERP crop is susceptible to projection distortion, particularly for regions away from the equator. We therefore reproject each candidate region into a local perspective view centered on the instance and extract a CLIP~\cite{radford2021clip} image feature $f_{\mathrm{img}}^i$ from the rectified patch. If a valid concept label is available, we further encode it as a CLIP text feature $f_{\mathrm{text}}^i$. The segment feature $f_{\mathrm{seg}}^i$ is then computed using a $\lambda$-weighted semantic fusion rule,
\begin{equation}
f_{\mathrm{seg}}^i=
\begin{cases}
\lambda f_{\mathrm{img}}^i+(1-\lambda)f_{\mathrm{text}}^i,
& \text{if } f_{\mathrm{text}}^i \text{ is available},\\[4pt]
f_{\mathrm{img}}^i,
& \text{otherwise},
\end{cases}
\label{eq:semantic_fusion}
\end{equation}
where $\lambda\in[0,1]$ balances visual and textual semantics.

After processing $O_t$, we obtain
\begin{equation}
S_t=\{s_t^i\}_{i=1}^{N_t},
\qquad
s_t^i=
\left(
P_{\mathrm{seg}}^i,
f_{\mathrm{seg}}^i
\right),
\label{eq:segment_observation}
\end{equation}
where $f_{\mathrm{img}}^i$ and $f_{\mathrm{text}}^i$ are retained for subsequent prototype updates.

\noindent\textbf{Rotation-Based Seam Recovery.}
ERP seam is an artificial projection boundary rather than a true scene boundary. Objects crossing the left and right image borders may therefore be fragmented into incomplete masks. Since ERP images are horizontally periodic, a cyclic shift preserves the scene content while changing the seam location. We use this property to recover seam-crossing instances. When a proposal touches an image boundary, we regard it as a seam candidate and define a local re-detection region according to the spatial extent of its mask.

We cyclically shift the ERP image to move the candidate away from the seam and perform re-detection only within the corresponding local region. The recovered masks are mapped back to the original ERP coordinates and verified against boundary proposals using semantic and spatial consistency. Verified masks are used to refine the original proposals before 3D lifting. This recovery improves seam-crossing segment completeness while keeping the additional detection cost localized.

\subsection{Segment-to-Object Association and Map Update}
\label{subsec:association_update}



Given the current segments $S_t=\{s_t^i\}$ and object map $M_{t-1}=\{o_k\}$, we associate each segment with an existing object or initialize a new one. Sparse ERP viewpoints often capture different partial surfaces of the same object, weakening cross-view geometric overlap, while the wide field of view introduces competition among nearby or repeated instances. We therefore first resolve reliable matches geometrically and then use spatially constrained semantic selection for the remaining segments, as shown in Fig.~\ref{fig:association}.

Each object $o_k$ maintains an aggregated point cloud $P_k$ and separate image and text prototypes, $f_k^{\mathrm{img}}$ and $f_k^{\mathrm{text}}$. Their separation preserves modality-specific information and allows flexible semantic fusion. Applying the same fusion rule as Eq.~\eqref{eq:semantic_fusion} to the object prototypes yields the fused object feature $f_k$. When no text prototype is available, the corresponding image feature is used directly.

\noindent\textbf{Geometry-First Association.}
We first prune spatially distant objects by center distance, then measure the geometric support between segment $s_t^i$ and each remaining object $o_k$ using the directional observation-to-object overlap
\begin{equation}
S_{\mathrm{geo}}(s_t^i,o_k)
=
\frac{1}{|P_{\mathrm{seg}}^i|}
\sum_{\mathbf{p}\in P_{\mathrm{seg}}^i}
\mathbb{I}
\left[
\min_{\mathbf{q}\in P_k}
\|\mathbf{p}-\mathbf{q}\|_2<r
\right],
\label{eq:geometry_score}
\end{equation}
where $r$ is a local distance tolerance. This directional normalization measures how much of the current observation is supported by the accumulated object geometry without penalizing surfaces integrated from other viewpoints. The segment is directly assigned to the object with the highest score if it exceeds $\tau_{\mathrm{1}}$; otherwise, it proceeds to semantic association.

\noindent\textbf{Spatially Constrained Semantic Association.}
For each unresolved segment, we first retain objects with local point-cloud overlap in either direction, according to the larger of the observation-to-object and object-to-observation overlaps. This permissive constraint removes spatially disconnected objects while preserving plausible correspondences between partial ERP observations.

The retained candidates are ranked by
\begin{equation}
S_{\mathrm{sem}}(s_t^i,o_k)
=
\lambda_{\mathrm{sem}}
\cos(f_{\mathrm{seg}}^i,f_k)
+
\lambda_{\mathrm{sp}}
\exp\!\left(
-\frac{d(s_t^i,o_k)}{d_{\max}}
\right),
\label{eq:semantic_association}
\end{equation}
where the semantic term provides the main association cue and the distance term acts as a weak spatial prior. Since a single ERP view may contain multiple nearby or repeated instances with similar semantics, we require both sufficient compatibility and relative separability. Let $S_{\mathrm{sem}}^{(1)}$ and $S_{\mathrm{sem}}^{(2)}$ be the highest and second-highest candidate scores. The top-ranked object is accepted only if
\begin{equation}
S_{\mathrm{sem}}^{(1)}>\tau_{\mathrm{2}},
\qquad
S_{\mathrm{sem}}^{(1)}-S_{\mathrm{sem}}^{(2)}
>\tau_{\mathrm{3}}.
\label{eq:semantic_acceptance}
\end{equation}
When only one candidate remains, only the absolute criterion is applied. Segments rejected by both stages initialize new map objects.

\noindent\textbf{Map Update.}
After association, $P_{\mathrm{seg}}^i$ is integrated into $P_k$. The image and text prototypes are updated independently using running means over their valid observations, preserving modality-specific information for subsequent semantic association and feature readout.

\begin{figure}[t]
    \centering
    \includegraphics[width=\linewidth]{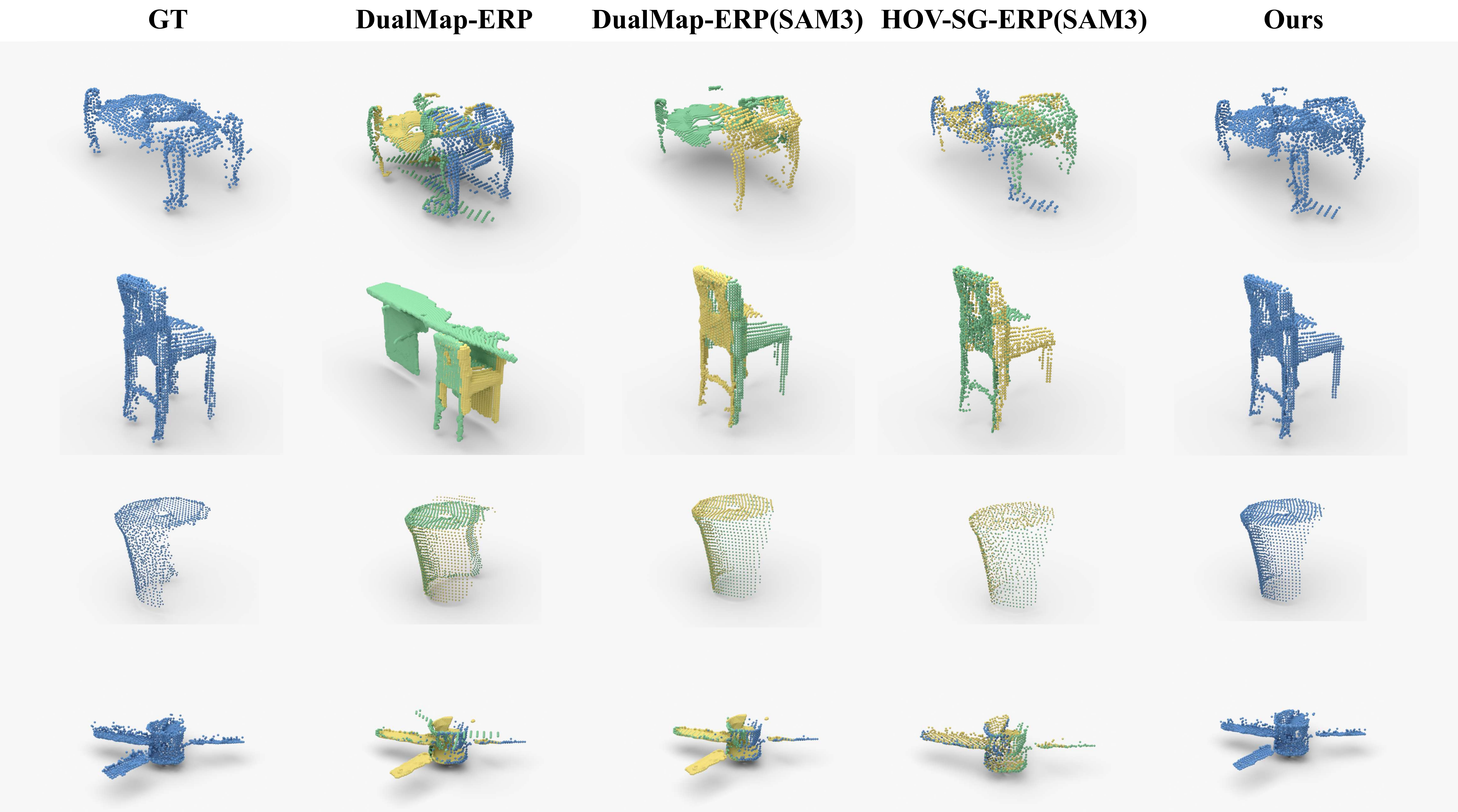}
    \caption{
    Qualitative comparison of object completeness on HM3D.
    Our method recovers more complete and coherent object-level predictions, while the baseline methods exhibit more fragmented or incomplete object reconstructions.
    }
    \label{fig:hm3d_object_cases}
\end{figure}

\begin{table*}[t]
\centering
\begin{tabular}{llcccc}
\toprule
\textbf{Method} & \textbf{Input} & \textbf{Frames}
& \textbf{mIoU} $\uparrow$ & \textbf{F-mIoU} $\uparrow$
& \textbf{mAcc} $\uparrow$ \\
\midrule
ConceptGraphs$^\dagger$ & Pinhole & -- & 15.01 & 38.58 & 35.59 \\
HOV-SG$^\dagger$ & Pinhole & 200 & 20.50 & 48.46 & 38.35 \\
DualMap$^\dagger$ & Pinhole & 200 & 25.38 & 52.07 & 40.24 \\
OVI-MAP$^\dagger$ & Pinhole & 200 & 20.16 & 47.97 & 38.28 \\
\midrule
HOV-SG-ERP & ERP & 5 & 13.41 & 26.86 & 23.31 \\
DualMap-ERP & ERP & 5 & 11.81 & 36.03 & 24.49 \\
OVI-MAP-ERP & ERP & 5 & 9.67 & 24.51 & 16.14 \\
\midrule
HOV-SG-ERP (SAM3) & ERP & 5 & 16.94 & 30.64 & 28.56 \\
DualMap-ERP (SAM3) & ERP & 5 & 22.03 & 49.30 & 38.36 \\
OVI-MAP-ERP (SAM3) & ERP & 5 & 11.34 & 31.71 & 19.27 \\
Ours & ERP & 5 & \textbf{28.70} & \textbf{60.35} & \textbf{45.10} \\
\bottomrule
\end{tabular}
\caption{Semantic mapping evaluation on Replica. Methods marked with
$^\dagger$ use perspective RGB-D inputs and are provided as references.
All other methods use ERP RGB-D inputs. Frame counts are per scene.
The best results are marked in bold.}
\label{tab:replica_main}
\end{table*}

\begin{table*}[t]
\centering
\small
\setlength{\tabcolsep}{4pt}
\begin{tabular}{lllcccccccc}
\toprule
\textbf{Dataset}
& \textbf{Method}
& \textbf{Segmentation}
& \textbf{Precision} $\uparrow$
& \textbf{Recall} $\uparrow$
& \textbf{TP} $\uparrow$
& \textbf{FP} $\downarrow$
& \textbf{Hit@10} $\uparrow$
& \textbf{Hit@25} $\uparrow$
& \textbf{Hit@100} $\uparrow$
& \shortstack{\textbf{All-GT}\\\textbf{Success@10} $\uparrow$} \\
\midrule
\multirow{6}{*}{\textbf{HM3D}}
& DualMap-ERP & Original
& 25.17 & 23.59 & 63 & 183
& 41.58 & 51.41 & 62.53 & 10.13 \\
& HOV-SG-ERP & Original
& 17.63 & 16.69 & 49 & 227
& 47.01 & 65.24 & 84.95 & 7.82 \\
\cmidrule(l){2-11}
& DualMap-ERP & SAM3
& 24.92 & 31.01 & 82 & 247
& 57.44 & 64.89 & 75.27 & 17.95 \\
& HOV-SG-ERP & SAM3
& \textbf{33.72} & 26.85 & 74 & 142
& 44.14 & 60.92 & 84.19 & 12.22 \\
& OVI-MAP-ERP & SAM3
& 28.95 & 5.81 & 17 & \textbf{39}
& 57.79 & 76.61 & 84.15 & 3.34 \\
& Ours & SAM3
& 33.17 & \textbf{32.48} & \textbf{86} & 181
& \textbf{68.53} & \textbf{79.47} & \textbf{90.44} & \textbf{22.16} \\
\midrule
\multirow{3}{*}{\textbf{M3D}}
& DualMap-ERP & SAM3
& 11.30 & \textbf{44.55} & \textbf{251} & 2368
& 51.63 & 62.20 & 79.65 & 22.70 \\
& HOV-SG-ERP & SAM3
& 16.98 & 35.68 & 207 & 1238
& 44.71 & 66.47 & 89.38 & 15.84 \\
& OVI-MAP-ERP & SAM3
& \textbf{22.66} & 15.39 & 80 & \textbf{336}
& 47.82 & 67.83 & 79.00 & 7.54 \\
& Ours & SAM3
& 17.61 & 42.96 & 249 & 1444
& \textbf{68.45} & \textbf{81.68} & \textbf{94.39} & \textbf{29.41} \\
\bottomrule
\end{tabular}
\caption{Object-level mapping evaluation on HM3D and
M3D. The best result in each metric is bolded within each dataset.}
\label{tab:hm3d_main_full}
\end{table*}

\section{Experiments}

\subsection{Experimental Setup}

\noindent\textbf{Datasets and evaluation metrics.}
We evaluate semantic mapping on Replica~\cite{Replica_Straub2019} and object-level mapping on HM3D~\cite{hm3d_Yadav_2023_CVPR} and M3D~\cite{chang2017matterport3d}.
Replica provides controlled indoor scenes for evaluating scene-level semantic mapping, while HM3D and M3D are used to assess object-level mapping and retrieval in larger indoor environments.
For Replica, we report mean IoU (mIoU), frequency-weighted IoU (F-mIoU), and mean accuracy (mAcc) following prior work~\cite{jiang2025dualmap}.
For HM3D and M3D, we report object-level Precision, Recall, true-positive (TP) and false-positive (FP) counts, Hit@$K$, and All-GT Success@$K$.
Predicted and ground-truth (GT) objects are matched one-to-one using a 3D axis-aligned bounding-box IoU threshold of 0.5.
Hit@$K$ measures whether the correct class appears among the top-$K$ ranked labels for matched objects, while All-GT Success@$K$ reports the fraction of all GT objects that are successfully matched and have the correct class ranked in the top $K$.
To evaluate seam recovery, we report Seam mIoU and Split Rate on GT instances crossing the ERP seam, measuring mask completeness and fragmentation, respectively.
In scene-level evaluations, we exclude large background classes such as \textit{wall}, \textit{floor}, and \textit{ceiling}.
Detailed metric definitions are provided in the supplementary material.

\noindent\textbf{Baselines and input setting.}
We compare with ConceptGraphs~\cite{gu2024conceptgraphs},
HOV-SG~\cite{werby2024hierarchical}, OVI-MAP~\cite{Deng_2026_CVPR}, and DualMap~\cite{jiang2025dualmap}, and include their original pinhole-input results for reference.
For panoramic evaluation, we adapt HOV-SG, OVI-MAP, and DualMap to ERP RGB-D observations.
We back-project radial depth along spherical camera rays and adapt other camera-dependent operations where needed.
To examine the influence of the segmentation frontend, we further evaluate SAM3-based variants of the ERP-adapted baselines by replacing their original proposal generators while keeping their respective mapping backends unchanged.
This controlled comparison separates improvements from stronger proposals from those introduced by our association and update strategy.
For brevity, ``SAM3'' in the main comparisons denotes SAM3 with complementary FastSAM proposals, unless otherwise specified.

\noindent\textbf{Implementation details.}
We use SAM3 with a concept prompt set for proposal generation and FastSAM to complement missed instances. Boundary proposals are refined through rotation-based seam recovery, and each retained mask is locally reprojected for CLIP image feature extraction. Image and text features are maintained separately and fused using the same fixed weighting rule for object association and final semantic representation. All weights and thresholds are fixed across scenes, with detailed settings provided in the supplementary material.

\noindent\textbf{View sampling.}
All ERP-based methods share the same sampled viewpoints. We remove poses caused by in-place rotations and determine the number of selected views according to the valid trajectory length. We then select spatially dispersed viewpoints by prioritizing a large minimum distance between camera centers. We use five views for the single-room Replica scenes and set the HM3D view budget to one twentieth of the valid trajectory poses.

\subsection{Main Results}
We report quantitative results on Replica, HM3D, and M3D, with qualitative comparisons on Replica and HM3D. Additional experimental analyses and qualitative results, including real-world evaluations on Holo360D~\cite{ou2026holo360d}, are provided in the supplementary material.


\noindent\textbf{Results on Replica.}
As shown in Table~\ref{tab:replica_main}, directly adapting existing object-level mapping methods to sparse ERP inputs leads to substantial performance degradation.
Replacing their original segmentation frontends with SAM3-based proposals improves the performance of all three ERP-adapted baselines, demonstrating the importance of proposal quality under panoramic observations.
Nevertheless, under the same five-frame ERP setting and proposal frontend, our method further improves mIoU from 22.03 to 28.70 over DualMap-ERP (SAM3), with consistent gains in F-mIoU and mAcc.
These results indicate that stronger proposals alone are insufficient to achieve reliable semantic mapping, and that effective cross-view association and object updates provide additional benefits.

Figure~\ref{fig:replica_qualitative} further shows that our method produces more accurate and spatially coherent semantic predictions than the ERP-adapted baselines.




\noindent\textbf{Object-Level Results on HM3D and M3D.}
We evaluate object-level mapping on HM3D and M3D to assess object consistency and semantic retrieval under sparse panoramic observations.
As shown in Table~\ref{tab:hm3d_main_full}, our method achieves improved object recovery and retrieval on HM3D, increasing the number of true-positive objects from 82 to 86 and Hit@10 from 57.44 to 68.53 over DualMap-ERP (SAM3).
Similar improvements are observed on M3D, where our method maintains a comparable number of recovered objects while substantially improving semantic retrieval.
These results demonstrate the effectiveness of the proposed association and update strategy across different indoor datasets.

Qualitative comparisons on HM3D in Fig.~\ref{fig:hm3d_object_cases} further show that our method produces more complete and coherent object-level predictions, whereas baseline methods exhibit more fragmented or incomplete reconstructions.


\subsection{Ablation Study}

\noindent\textbf{Effect of Two-Stage Association.}
Table~\ref{tab:ablation_two_stage} shows the complementary roles of the two association stages. Stage-G alone achieves the highest TP count but lower Precision, indicating that geometry-based matching recovers more objects at the cost of increased false associations. Stage-S alone improves Precision but yields lower TP and Hit@10, as semantic selection without the geometric stage cannot fully exploit reliable spatial correspondences. Combining both stages retains strong object recovery while achieving the highest Precision and Hit@10. Compared with DualMap's joint association score, our strategy further improves object-level matching and semantic retrieval.

\begin{table}[ht]
\centering
\setlength{\tabcolsep}{1mm}
\begin{tabular}{ccccc}
\toprule
\textbf{Stage-G} & \textbf{Stage-S} & \textbf{Precision} $\uparrow$ & \textbf{TP} $\uparrow$ & \textbf{Hit@10} $\uparrow$ \\
\midrule
\checkmark &  & 24.76 & \textbf{90} & 68.15 \\
& \checkmark & 30.73 & 86 & 66.52 \\
\checkmark & \checkmark & \textbf{33.17} & 86 & \textbf{68.53} \\
\midrule
\multicolumn{2}{l}{DualMap joint score}
& 26.27 & 83 & 57.28 \\
\bottomrule
\end{tabular}
\caption{Ablation of the two-stage association strategy on HM3D, including a comparison with DualMap's joint association score. The best results are marked in bold.}
\label{tab:ablation_two_stage}
\end{table}

\begin{table}[ht]
\centering
\setlength{\tabcolsep}{1mm}
\begin{tabular}{ccccc}
\toprule
\textbf{Sampling Ratio} & \textbf{Frames} & \textbf{Precision} $\uparrow$ & \textbf{TP} $\uparrow$ & \textbf{Hit@10} $\uparrow$ \\
\midrule
$1/10$ & 50 & 28.38 & \textbf{92} & 67.32 \\
$1/15$ & 33 & 30.14 & 86 & 68.51 \\
$1/20$ & 25 & \textbf{33.17} & 86 & \textbf{68.53} \\
$1/25$ & 19 & 32.27 & 81 & 68.26 \\
\bottomrule
\end{tabular}
\caption{Effect of the HM3D sampling ratio. Frames denotes the average number of sampled ERP frames per scene. The best results are marked in bold.}
\label{tab:ablation_sampling}
\end{table}

\noindent\textbf{Effect of Sampling Density.}
The results across different sampling densities in Table~\ref{tab:ablation_sampling} indicate that increasing the view budget does not necessarily improve object-level mapping. Denser sampling recovers slightly more objects but introduces more redundant or noisy hypotheses, leading to lower Precision. The $1/20$ setting retains the same TP count as $1/15$ while achieving the highest Precision and Hit@10, indicating that sparse panoramic observations already provide sufficient evidence for reliable object-level mapping.

\noindent\textbf{Effect of Seam Recovery.}
As shown in Table~\ref{tab:seam_recovery}, SR increases Seam mIoU from 26.30 to 30.44 and reduces the proportion of seam-crossing instances represented by multiple masks from 18.34\% to 2.77\%. These results show that SR improves best-mask coverage and substantially mitigates fragmentation caused by the artificial ERP boundary. 

\begin{table}[ht]
\centering
\setlength{\tabcolsep}{2.5mm}
\begin{tabular}{lcc}
\toprule
Method & Seam mIoU $\uparrow$ & Split Rate $\downarrow$ \\
\midrule
w/o SR & 26.30 & 18.34 \\
w/ SR & \textbf{30.44} & \textbf{2.77} \\
\bottomrule
\end{tabular}
\caption{Evaluation of rotation-based seam recovery on Replica. Seam mIoU measures mask completeness, while Split Rate measures seam-induced fragmentation. The best results are marked in bold.}
\label{tab:seam_recovery}
\end{table}


\section{Conclusion}
We study open-vocabulary object-level 3D mapping under sparse panoramic RGB-D observations. Here, the main difficulty is not long-horizon accumulation under dense overlap, but maintaining object identity and map consistency from sparse evidence. To this end, we present an ERP-based mapping framework combining panoramic segment observation construction with an object-level association and update strategy. Experiments on Replica, M3D and HM3D show the proposed method achieves competitive mapping performance with substantially fewer observations while improving semantic ranking quality.

The current framework has several limitations. Its performance still strongly depends on 2D proposal quality, and SAM3 is computationally costly. Future work will explore lightweight instance segmentation frontends, more robust object association under incomplete evidence, and extensions to active embodied mapping settings.

\bibliography{bibliography}

\clearpage
\appendix
\section{Technical Supplement}
\subsection{Implementation details}
\label{app:implementation}

\paragraph{Panoramic Observations and View Sampling.}
All panoramic RGB-D observations are represented as ERP images at a resolution of $1024\times512$. Camera extrinsics are provided by the corresponding dataset trajectories as camera-to-world transformation matrices. During panoramic observation generation, the poses are rectified to a common horizontal coordinate convention and the camera height is normalized across scenes. The camera center of each view is then obtained from the translation component of its pose. We remove poses corresponding to in-place camera rotations and perform view selection according to the spatial distribution of the remaining camera centers rather than their temporal or frame-index intervals.

For Replica, each scene contains ten candidate viewpoints, from which we select five spatially dispersed views. The selected set prioritizes a large minimum pairwise Euclidean distance between camera centers, with deterministic tie breaking favoring a more uniform spatial distribution. For HM3D, we follow the trajectories adopted by prior work and use different sampling rates to determine how many views to retain, while similarly favoring spatially separated viewpoints. For Matterport3D, all compared ERP-based methods process the same ordered set of views without additional subsampling.

\paragraph{Datasets.}
For Replica, we evaluate all eight scenes, namely
\texttt{office0}--\texttt{office4} and \texttt{room0}--\texttt{room2}. For object-level evaluation, we use four HM3D scenes (\texttt{00824}, \texttt{00829}, \texttt{00843}, and \texttt{00861}) and three Matterport3D scenes
(\texttt{2t7WUuJeko7}, \texttt{jtcxE69GiFV}, and \texttt{pa4otMbVnkk}). The selected HM3D and Matterport3D scenes complement Replica by testing object-level mapping from panoramic observations in larger and more structurally complex indoor environments.

\paragraph{Association and Semantic Parameters.}
We use a single parameter configuration across all scenes and datasets without scene-specific tuning. In Stage-G, spatially distant objects are first pruned by center distance, after which geometric compatibility is measured solely using the directional observation-to-object overlap. We set the local distance tolerance to $r=0.02\,\mathrm{m}$ and directly associate a segment with the object having the highest geometric score when $S_{\mathrm{geo}}>\tau_1$, where $\tau_1=0.75$. Segments not assigned in Stage-G are passed to Stage-S, where candidate objects are first restricted using the bidirectional local-overlap constraint described in the main paper. The semantic association score combines feature similarity and a weak spatial prior with $\lambda_{\mathrm{sem}}=0.7$, $\lambda_{\mathrm{sp}}=0.3$, and $d_{\max}=1.2\,\mathrm{m}$. The top-ranked candidate is accepted when
\[
S_{\mathrm{sem}}^{(1)}>\tau_2
\quad\text{and}\quad
S_{\mathrm{sem}}^{(1)}-S_{\mathrm{sem}}^{(2)}>\tau_3,
\]
where $\tau_2=0.58$ and $\tau_3=0.08$. When only one candidate remains, only the absolute semantic threshold is applied. Segments rejected by both stages initialize new map objects. These parameters are selected once and kept fixed throughout all experiments, and small variations around the reported values do not materially affect the association behavior.

For multimodal semantic fusion, we set $\lambda=0.7$, corresponding to image and text weights of $0.7$ and $0.3$, respectively. We follow the fusion configuration adopted by DualMap to maintain a consistent semantic setting for comparison, rather than tuning this weight specifically for our method. Image and text prototypes are maintained independently and fused on demand for association and final semantic readout.

\paragraph{Metric Definitions}
For semantic segmentation evaluation on Replica, we report mIoU, F-mIoU, and mAcc following the evaluation protocol of DualMap.
Let $C$ be the number of evaluated classes, and let $\mathrm{TP}_i$, $\mathrm{FP}_i$, and $\mathrm{FN}_i$ denote the true positives, false positives, and false negatives of class $i$.
These metrics are computed as
\begin{equation}
\mathrm{mIoU}
=
\frac{1}{C}
\sum_{i=1}^{C}
\frac{\mathrm{TP}_i}
{\mathrm{TP}_i+\mathrm{FP}_i+\mathrm{FN}_i},
\end{equation}
\begin{equation}
\mathrm{F\text{-}mIoU}
=
\sum_{i=1}^{C}
\frac{\mathrm{TP}_i+\mathrm{FN}_i}
{\sum_{j=1}^{C}(\mathrm{TP}_j+\mathrm{FN}_j)}
\cdot
\frac{\mathrm{TP}_i}
{\mathrm{TP}_i+\mathrm{FP}_i+\mathrm{FN}_i},
\end{equation}
\begin{equation}
\mathrm{mAcc}
=
\frac{1}{C}
\sum_{i=1}^{C}
\frac{\mathrm{TP}_i}
{\mathrm{TP}_i+\mathrm{FN}_i}.
\end{equation}

For HM3D and Matterport3D, we evaluate object-level mapping results.
After one-to-one matching between predicted and ground-truth objects, a predicted object is counted as a true positive if its 3D IoU with the matched ground-truth object is at least $0.5$.
Predicted and ground-truth objects without a valid match are counted as false positives and false negatives, respectively.
Object-level precision is computed as
\begin{equation}
\mathrm{Pre}
=
\frac{\mathrm{TP}}
{\mathrm{TP}+\mathrm{FP}}.
\end{equation}
Object-level recall measures the fraction of evaluated ground-truth objects that are successfully matched:
\begin{equation}
\mathrm{Recall}
=
\frac{\mathrm{TP}}
{\mathrm{TP}+\mathrm{FN}}.
\end{equation}

For open-vocabulary retrieval, Hit@K is computed over true-positive objects.
For each matched object, we rank all class names in the evaluation vocabulary by their cosine similarity to the final object feature, and Hit@K measures whether the ground-truth class appears in the top-$K$ retrieved labels.
Thus, Pre measures the reliability of predicted objects under IoU-based matching, FP Objects reflects spurious object insertions, and Hit@K evaluates semantic retrieval on correctly matched objects.

We also report All-GT Success@K, which measures the fraction of all evaluated ground-truth objects that are both geometrically matched and correctly labeled within the top-$K$ predictions.
Let $H_K$ denote the number of true-positive matches for which the ground-truth class appears among the top-$K$ retrieved labels.
All-GT Success@K is computed as
\begin{equation}
\text{All-GT Success@}K
=
\frac{H_K}
{\mathrm{TP}+\mathrm{FN}}.
\end{equation}
Unlike Hit@K, which normalizes by $\mathrm{TP}$, this metric counts unmatched ground-truth objects as failures.

For seam recovery, we evaluate only ground-truth instances crossing the horizontal ERP boundary. The evaluation is conducted on 289 seam-crossing instances from 40 Replica ERP frames shared by both settings. Let $\mathcal{G}_{\mathrm{seam}}$ denote the set of seam-crossing ground-truth masks and $\mathcal{P}$ denote the predicted masks. The overlap between a prediction $p\in\mathcal{P}$ and a ground-truth instance $g\in\mathcal{G}_{\mathrm{seam}}$ is
\begin{equation}
\mathrm{IoU}(p,g)
=
\frac{|p\cap g|}
{|p\cup g|}.
\end{equation}
Seam mIoU measures mask completeness by averaging the best prediction for each seam-crossing instance:
\begin{equation}
\mathrm{Seam\ mIoU}
=
\frac{1}{|\mathcal{G}_{\mathrm{seam}}|}
\sum_{g\in\mathcal{G}_{\mathrm{seam}}}
\max_{p\in\mathcal{P}}
\mathrm{IoU}(p,g).
\end{equation}
A higher Seam mIoU indicates that the predicted mask more completely covers the object across the ERP boundary.

Split Rate measures seam-induced fragmentation. For each ground-truth instance, we count the predictions with non-negligible overlap:
\begin{equation}
n_g
=
\left|
\left\{
p\in\mathcal{P}
\mid
\mathrm{IoU}(p,g)\geq\tau_{\mathrm{frag}}
\right\}
\right|,
\end{equation}
where $\tau_{\mathrm{frag}}=0.1$. A ground-truth instance is regarded as split if it overlaps with at least two predicted masks. Split Rate is therefore defined as
\begin{equation}
\mathrm{Split\ Rate}
=
\frac{1}{|\mathcal{G}_{\mathrm{seam}}|}
\sum_{g\in\mathcal{G}_{\mathrm{seam}}}
\mathbb{I}(n_g\geq2).
\end{equation}
A lower Split Rate indicates fewer objects fragmented by the artificial ERP boundary. Both Seam mIoU and Split Rate are reported as percentages.

\paragraph{Computational Cost.}
Table~\ref{tab:runtime_replica} summarizes the scene-level runtime on Replica. The end-to-end runtime includes per-view RGB-D data loading, online perception, map updates, and final map saving, while excluding one-time dataset and model initialization. Seam recovery is enabled in this evaluation. We additionally profile its computational overhead in a separate run, yielding an average runtime of $1.295\,\mathrm{s}$ per ERP view. Both ERP runs use SAM3 for proposal generation and reach a peak PyTorch GPU memory allocation of $23.56\,\mathrm{GiB}$.

\begin{table}[t]
\centering
\small
\setlength{\tabcolsep}{5pt}
\begin{tabular}{lcc}
\toprule
\textbf{Method} & \textbf{Views/scene} & \textbf{Time (s/scene)} \\
\midrule
\multicolumn{3}{l}{\textit{ERP inputs}} \\
DualMap-ERP (SAM3)  & 5   & 100.0 \\
PanoOVM            & 5   & 86.6 \\
\midrule
\multicolumn{3}{l}{\textit{Pinhole-input references}} \\
DualMap (MobileSAM) & 200 & 483.6 \\
DualMap (SAM3)      & 200 & 782.4 \\
\bottomrule
\end{tabular}
\caption{End-to-end mapping time on Replica. The measured runs used an NVIDIA A100.}
\label{tab:runtime_replica}
\end{table}


\paragraph{Prompt Examples.}
We use a fixed set of text prompts as the input vocabulary for SAM3. For Replica, we follow DualMap and adopt the same indoor object vocabulary to ensure a fair comparison under the single-scene indoor evaluation setting. 
For HM3D and Matterport3D, we use a fixed dataset-level indoor vocabulary that covers common structural elements, furniture, appliances, and daily objects appearing in large indoor environments. The prompt vocabulary is fixed before evaluation and shared across all scenes within each dataset, without any scene-specific tuning or test-scene adaptation.

\begin{figure*}[t]
    \centering
    \includegraphics[width=\textwidth]{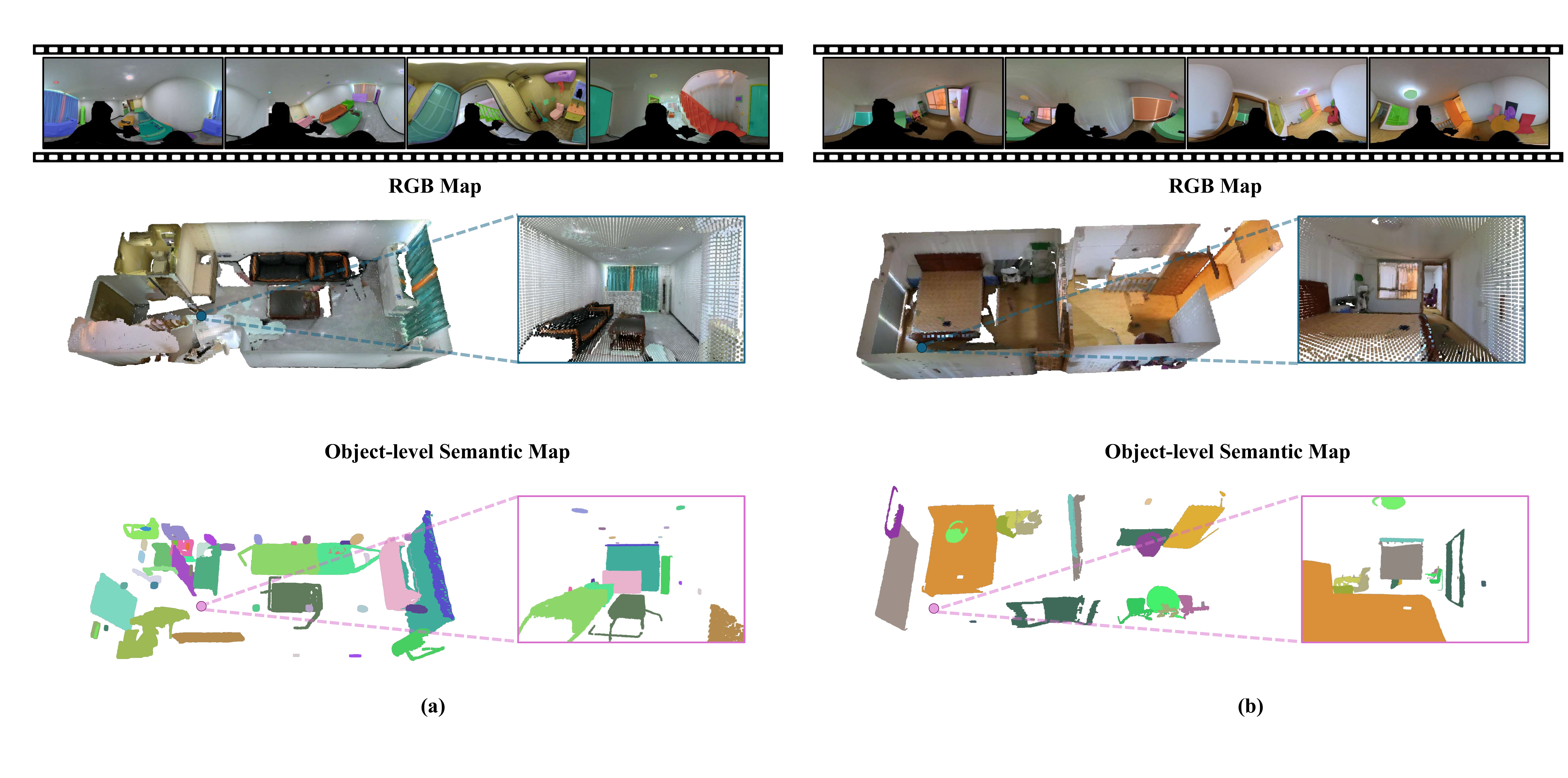}
    \caption{Qualitative results on two real-world scenes from Holo360D. For each scene, four sparse ERP RGB-D observations are used to construct an RGB map and an object-level semantic map, where different colors distinguish mapped object instances. The inset views render the RGB and semantic maps from interior viewpoints, providing a clearer view of the reconstructed scene and its object-level decomposition.}
    \label{fig:real_world_medium}
    \vspace{-0.5em}
\end{figure*}

\subsection{Additional experiments}
\label{app:add_exp}

\noindent{Replica prompts.}
\{{\small\raggedright
\texttt{chair}, \texttt{sofa}, \texttt{table}, \texttt{bed}, \texttt{desk}, 
\texttt{cabinet}, \texttt{shelf}, \texttt{book}, \texttt{lamp}, \texttt{tv}, 
\texttt{television stand}, \texttt{refrigerator}, \texttt{microwave}, \texttt{oven}, 
\texttt{sink}, \texttt{washing machine}, \texttt{dryer}, \texttt{stove}, 
\texttt{dishwasher}, \texttt{toaster}, \texttt{kettle}, \texttt{coffee maker}, 
\texttt{towel}, \texttt{toilet}, \texttt{shower}, \texttt{bathtub}, \texttt{mirror}, 
\texttt{picture frame}, \texttt{door}, \texttt{window}, \texttt{floor lamp}, 
\texttt{ceiling lamp}, \texttt{fan}, \texttt{air conditioner}, \texttt{heater}, 
\texttt{carpet}, \texttt{rug}, \texttt{trash can}, \texttt{recycling bin}, 
\texttt{iron}, \texttt{ironing board}, \texttt{broom}, \texttt{vacuum cleaner}, 
\texttt{trash bag}, \texttt{laundry basket}, \texttt{tissues}, 
\texttt{soap dispenser}, \texttt{toilet paper}, \texttt{toothbrush}, 
\texttt{toothpaste}, \texttt{hair dryer}, \texttt{shampoo}, \texttt{conditioner}, 
\texttt{conditioner dispenser}, \texttt{toilet brush}, \texttt{shampoo bottle}, 
\texttt{soap bar}, \texttt{candle}, \texttt{plant}, \texttt{pot}, \texttt{vase}, 
\texttt{clock}, \texttt{speaker}, \texttt{remote control}, \texttt{fan heater}, 
\texttt{curtains}, \texttt{blinds}, \texttt{curtain rod}, \texttt{frame}, 
\texttt{desk chair}, \texttt{bed frame}, \texttt{dresser}, \texttt{nightstand}, 
\texttt{wardrobe}, \texttt{closet}, \texttt{pillows}, \texttt{blanket}, 
\texttt{mattress}, \texttt{pillowcase}, \texttt{slippers}, \texttt{shoes}, 
\texttt{hangers}, \texttt{coat rack}, \texttt{wall}, \texttt{floor}, 
\texttt{ceiling}, \texttt{staircase}, \texttt{hallway}, \texttt{entryway}, 
\texttt{shelf unit}, \texttt{drawer}, \texttt{light switch}, \texttt{outlet}, 
\texttt{plug}, \texttt{router}, \texttt{computer}, \texttt{monitor}, 
\texttt{keyboard}, \texttt{mouse}, \texttt{printer}, \texttt{unknown}.\}
\par}

\medskip

\noindent{HM3D and Matterport3D prompts.}
\{{\small\raggedright
\texttt{wall}, \texttt{floor}, \texttt{ceiling}, \texttt{door}, \texttt{window}, 
\texttt{stairs}, \texttt{railing}, \texttt{table}, \texttt{chair}, \texttt{sofa}, 
\texttt{bed}, \texttt{desk}, \texttt{cabinet}, \texttt{shelf}, \texttt{bookshelf}, 
\texttt{coffee table}, \texttt{dining table}, \texttt{nightstand}, 
\texttt{dresser}, \texttt{wardrobe}, \texttt{closet}, \texttt{tv stand}, 
\texttt{bench}, \texttt{stool}, \texttt{armchair}, \texttt{refrigerator}, 
\texttt{microwave}, \texttt{oven}, \texttt{stove}, \texttt{dishwasher}, 
\texttt{washing machine}, \texttt{dryer}, \texttt{air conditioner}, 
\texttt{heater}, \texttt{fan}, \texttt{vacuum cleaner}, \texttt{sink}, 
\texttt{faucet}, \texttt{toilet}, \texttt{bathtub}, \texttt{shower}, 
\texttt{countertop}, \texttt{ceiling light}, \texttt{chandelier}, 
\texttt{pendant light}, \texttt{table lamp}, \texttt{floor lamp}, 
\texttt{desk lamp}, \texttt{rug}, \texttt{carpet}, \texttt{curtain}, 
\texttt{blinds}, \texttt{pillow}, \texttt{blanket}, \texttt{mirror}, 
\texttt{picture frame}, \texttt{plant}, \texttt{vase}, \texttt{clock}, 
\texttt{book}, \texttt{cup}, \texttt{plate}, \texttt{bowl}, \texttt{pot}, 
\texttt{pan}, \texttt{bottle}, \texttt{trash can}, \texttt{trash bag}, 
\texttt{laundry basket}, \texttt{storage box}, \texttt{keyboard}, 
\texttt{mouse}, \texttt{computer}, \texttt{monitor}, \texttt{laptop}, 
\texttt{printer}, \texttt{speaker}, \texttt{remote control}, \texttt{router}, 
\texttt{toilet paper}, \texttt{towel}, \texttt{soap dispenser}, 
\texttt{toothbrush}, \texttt{toothpaste}, \texttt{shampoo}, 
\texttt{hair dryer}, \texttt{kettle}, \texttt{toaster}, \texttt{coffee maker}, 
\texttt{shoes}, \texttt{slippers}, \texttt{hanger}, \texttt{coat rack}, 
\texttt{unknown}.\}
\par}



\paragraph{Retrieval beyond Exact Prompt Matches.}
We further examine open-vocabulary retrieval by grouping HM3D GT instances according to whether their normalized category names exactly match the proposal-generation prompts. All methods use the same retrieval vocabulary for both groups. As shown in Table~\ref{tab:prompt_match_retrieval}, our method achieves the highest Hit@10 and All-GT Success@10 among the compared methods for instances without exact prompt matches. Notably, its Hit@10 advantage over DualMap-ERP(SAM3) also persists when restricting the evaluation to instances geometrically matched by both methods. These results indicate that the object-level semantic features support retrieval beyond direct matches to the predefined detection prompts.

\begin{table*}[t]
\centering
\small
\setlength{\tabcolsep}{5pt}
\begin{tabular}{llccccc}
\toprule
\textbf{Prompt Match}
& \textbf{Method}
& \textbf{Geo. Matches}
& \textbf{Hit@10} $\uparrow$
& \textbf{Hit@25} $\uparrow$
& \textbf{Hit@100} $\uparrow$
& \textbf{All-GT Success@10} $\uparrow$ \\
\midrule
\multirow{4}{*}{Exact match}
& DualMap-ERP(SAM3)  & 193 & 85.67 & 90.36 & 91.02 & 38.05 \\
& HOV-SG-ERP(SAM3)   & 184 & 48.70 & 65.20 & 86.15 & 19.95 \\
& OVI-MAP-ERP(SAM3)  &  38 & 82.87 & \textbf{96.45} & \textbf{98.53} & 6.61 \\
& Ours         & \textbf{204} & \textbf{89.41} & 93.12 & 96.79 & \textbf{41.58} \\
\midrule
\multirow{4}{*}{No exact match}
& DualMap-ERP(SAM3)  & 138 & 21.54 & 32.72 & 55.08 & 4.62 \\
& HOV-SG-ERP(SAM3)   & 112 & 39.58 & 57.62 & \textbf{83.13} & 7.35 \\
& OVI-MAP-ERP(SAM3)  &  30 & 27.42 & 52.80 & 66.29 & 1.37 \\
& Ours         & \textbf{140} & \textbf{41.63} & \textbf{61.73} & 81.73 & \textbf{9.33} \\
\bottomrule
\end{tabular}
\caption{
Object-level retrieval on HM3D grouped by whether the normalized GT category name exactly matches a proposal-generation prompt. Geo. Matches denotes the number of geometrically matched GT instances. The best results within each group are marked in bold.
}
\label{tab:prompt_match_retrieval}
\end{table*}

\paragraph{Comparison with denser pinhole inputs.}
We further analyze whether denser perspective observations can compensate for the narrower per-frame field of view of pinhole inputs. 
For DualMap, we evaluate three pinhole settings with $226$, $451$, and $1127$ frames. 
For HOV-SG, we report the result with $226$ pinhole frames. 
This comparison is not intended to be strictly input-equivalent, since ERP and pinhole observations differ in camera model, field of view, and spatial coverage per frame. 
Instead, it provides an additional analysis of how increasing the number of perspective frames affects object coverage and open-vocabulary retrieval performance.

\begin{table*}[!h]
\centering
\begin{tabular}{llccccc}
\toprule
\textbf{Method} & \textbf{Input} & \textbf{Frames} & \textbf{TP $\uparrow$} & \textbf{Hit@10 $\uparrow$} & \textbf{Hit@25 $\uparrow$} & \textbf{Hit@100 $\uparrow$} \\
\midrule
HOV-SG      & Pinhole & 226  & 100 & 56.00 & 69.00 & 92.00 \\
DualMap     & Pinhole & 226  & 18  & 77.78 & 88.89 & 88.89 \\
DualMap     & Pinhole & 451  & 76  & 68.42 & 75.00 & 82.90 \\
DualMap     & Pinhole & 1127 & 109 & 57.79 & 66.05 & 75.22 \\
\midrule
Ours        & ERP     & 20   & 123  & 74.80 & 81.30 & 94.30 \\
\bottomrule
\end{tabular}
\caption{Additional comparison with denser pinhole inputs on HM3D scene \texttt{00824}.}
\label{tab:hm3d_00824_dense_pinhole}
\end{table*}

As shown in Table~\ref{tab:hm3d_00824_dense_pinhole}, increasing the number of pinhole frames improves object coverage for DualMap, as reflected by the increase in true-positive objects. 
However, higher object coverage alone does not necessarily lead to stronger open-vocabulary retrieval performance. 
Semantic retrieval also depends on the completeness of object representations and the consistency of the accumulated semantic features. 
The results therefore indicate that increasing the density of perspective inputs can recover more objects, but does not by itself guarantee better semantic quality. 
Compared with these denser pinhole settings, our method achieves a favorable balance between object coverage and semantic retrieval using only $20$ ERP frames. 
It obtains a number of true-positive objects comparable to the densest DualMap setting, while achieving strong Hit@K performance, including the highest Hit@100 scores. 
This comparison suggests that the broad per-frame spatial context provided by ERP observations can support object-level association and semantic readout under sparse observations, complementing the main results in the paper.

\paragraph{Cubemap inputs and a shared proposal frontend.}
We examine how the input representation affects the comparison with
DualMap on Replica. We use the same five source panoramas per scene
for DualMap-ERP and PanoOVM, and convert each panorama into six
perspective faces for DualMap's original pinhole mapping pipeline.
All configurations use the same SAM3 prompt set and FastSAM for
complementary proposal generation. We also evaluate DualMap with
these proposal generators in its 200-view pinhole setting to assess
its performance with the shared frontend on conventional perspective
inputs.

As shown in Table~\ref{tab:replica_input_frontend}, direct ERP processing gives DualMap slightly higher IoU scores than cubemap processing, with similar mAcc. The gap to PanoOVM persists when DualMap uses its original pinhole pipeline on cubemap faces from the same observations. A gap also remains in the 200-view pinhole reference after adopting the shared proposal frontend.

\begin{table}[t!]
\centering
\small
\setlength{\tabcolsep}{3pt}
\begin{tabular}{@{}llrrr@{}}
\toprule
\textbf{Method} & \textbf{Input (views)} &
\textbf{mIoU} & \textbf{F-mIoU} & \textbf{mAcc} \\
\midrule
DualMap (SAM3)     & Pinhole (200)        & 25.44 & 53.23 & 42.98 \\
DualMap-ERP (SAM3) & ERP (5)              & 22.03 & 49.30 & 38.36 \\
DualMap (SAM3)     & Cubemap ($5{\times}6$) & 19.42 & 48.22 & 38.77 \\
Ours            & ERP (5)              & \textbf{28.70} & \textbf{60.35} & \textbf{45.10} \\
\bottomrule
\end{tabular}
\caption{Semantic segmentation results on Replica. The ERP and
cubemap configurations share the same five source panoramas per scene.
SAM3 denotes SAM3 with complementary FastSAM proposals.}
\label{tab:replica_input_frontend}
\end{table}

\paragraph{Ablation on proposal generation strategies.}

\begin{table}[t!]
    \centering
    \begin{tabular}{lccc}
        \toprule
        Proposal strategy & mIoU $\uparrow$ & F-mIoU $\uparrow$ & mAcc $\uparrow$ \\
        \midrule
        YOLO-SAM & 19.94 & 40.37 & 34.10 \\
        SAM3 & 26.85 & 55.20 & 42.16 \\
        SAM3+FastSAM & \textbf{28.70} & \textbf{60.35} & \textbf{45.10} \\
        \bottomrule
    \end{tabular}
    \caption{
    Ablation study of proposal generation strategies on Replica.
    YOLO-SAM follows the proposal generation setting of DualMap, where YOLO is run with a predefined object vocabulary and the detected boxes are refined into masks by MobileSAM.
    SAM3 uses concept-guided proposals, and SAM3+FastSAM further adds non-overlapping supplementary masks from FastSAM.
    The best results are marked in bold.
    }
    \label{tab:proposal_ablation}
\end{table}

We further evaluate how proposal generation affects semantic mapping from sparse ERP observations.
As shown in Table~\ref{tab:proposal_ablation}, replacing the YOLO-SAM proposal pipeline with SAM3 consistently improves mIoU, F-mIoU, and mAcc by $6.91$, $14.83$, and $8.06$, respectively.
This result indicates that concept-guided mask generation provides more reliable object evidence than vocabulary-driven box detection followed by mask refinement under sparse panoramic inputs.
The gain is especially important in the ERP setting, where projection distortion and weak cross-view overlap make incomplete or inaccurate proposals difficult to correct during later association.

Adding FastSAM as a supplementary proposal source further improves mIoU, F-mIoU, and mAcc from $26.85$, $55.20$, and $42.16$ to $28.70$, $60.35$, and $45.10$, respectively.
This improvement suggests that proposal recall remains a limiting factor even with SAM3.
Non-overlapping FastSAM masks complement the primary concept-guided proposals by recovering missed or incomplete object regions, leading to better proposal coverage and more accurate final semantic maps.

\begin{figure}[!t]
    \centering    \includegraphics[width=\linewidth]{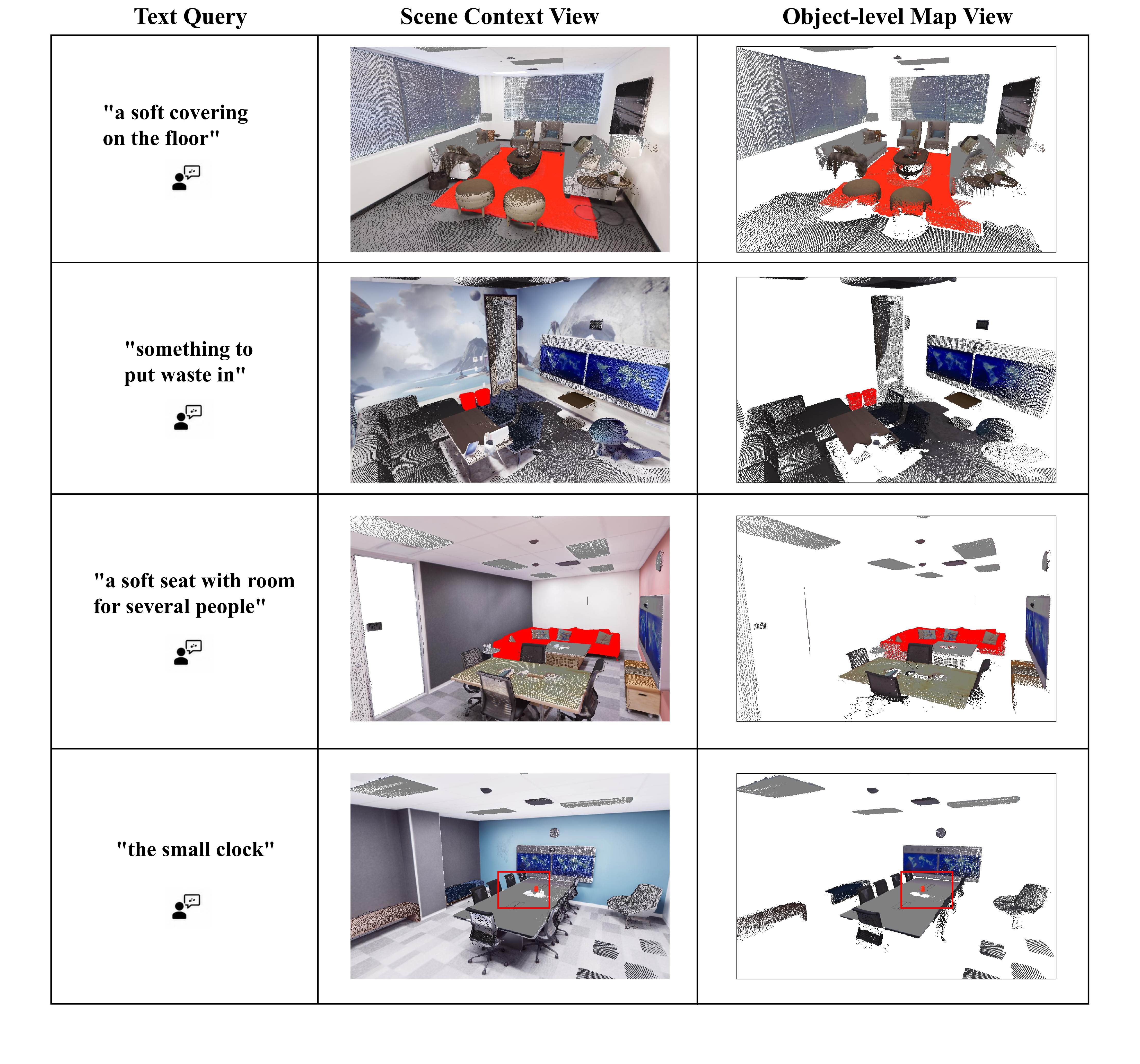}
    \caption{
    Language-based object retrieval on the constructed object-level maps.
    For each text query, relevant object instances are retrieved according to the similarity between the query embedding and object-level semantic features.
    The scene context and object-level map views show the retrieved instances in the reconstructed scene and their corresponding map representations, respectively. Retrieved objects are highlighted in red.
    }
    \label{fig:query_visualization}
\end{figure}

\subsection{Additional Qualitative Visualizations}

\paragraph{Open-vocabulary query visualization.}
We further demonstrate language-based object retrieval using text queries beyond direct category names.
The queries include descriptive expressions and category-based descriptions with additional attributes.
For each query, mapped objects are ranked according to the similarity between the query embedding and their semantic features, and the corresponding instances are retrieved.
As shown in Fig.~\ref{fig:query_visualization}, the retrieved objects can be localized in both the reconstructed scene and the object-level map.

\paragraph{ERP proposal generation visualization.}

\begin{figure}[!h]
    \centering
    \includegraphics[width=\linewidth]{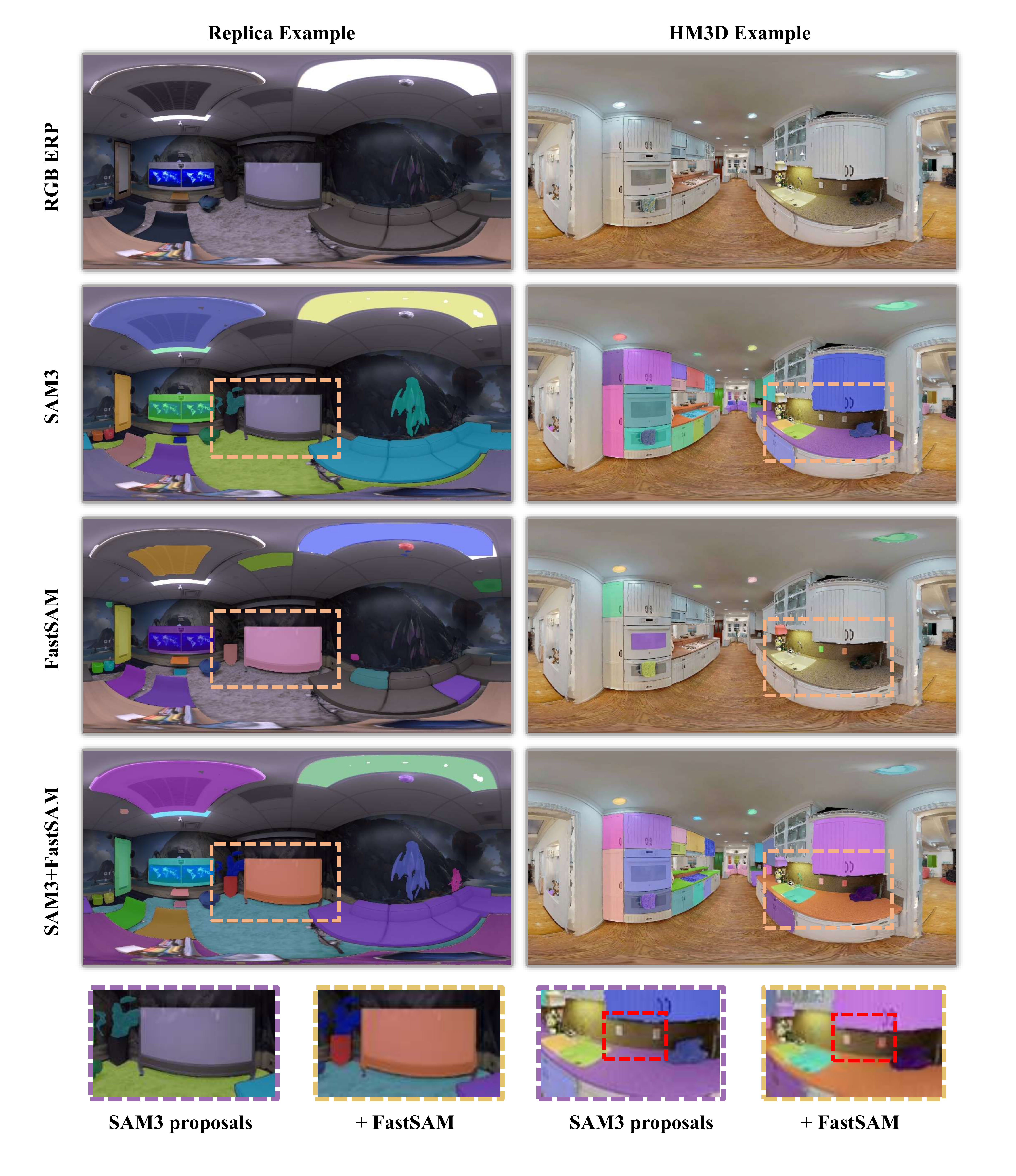}
    \caption{
    Qualitative visualization of ERP proposal generation on Replica and HM3D.
    Each example shows the original ERP RGB input, SAM3 proposals, FastSAM-added supplementary proposals, and the final combined proposal set.
    Zoomed regions highlight representative improvements in object-level coverage.
    }
    \label{fig_proposal_generation}
\end{figure}

We provide additional qualitative examples to illustrate the proposal generation process on ERP inputs. 
Fig.~\ref{fig_proposal_generation} compares the original ERP RGB images, the SAM3 proposals, the supplementary proposals introduced by FastSAM, and the final combined proposal sets on one Replica scene and one HM3D scene. 
SAM3 serves as the primary source of concept-guided object proposals, while FastSAM contributes additional non-overlapping masks that complement objects missed or only partially covered by SAM3. 
The zoomed regions highlight representative cases in cluttered object areas and panoramic regions with ambiguous boundaries, where the supplementary proposals improve the completeness of the proposal set. 
These visualizations qualitatively support the proposal generation strategy described in the Panoramic Segment Construction section and show that combining SAM3 with FastSAM provides more complete segment observations for subsequent 2D-to-3D lifting and object-level map construction.

\paragraph{HM3D large-scene visualization.}

\begin{figure}[!h]
    \centering    \includegraphics[width=0.95\linewidth]{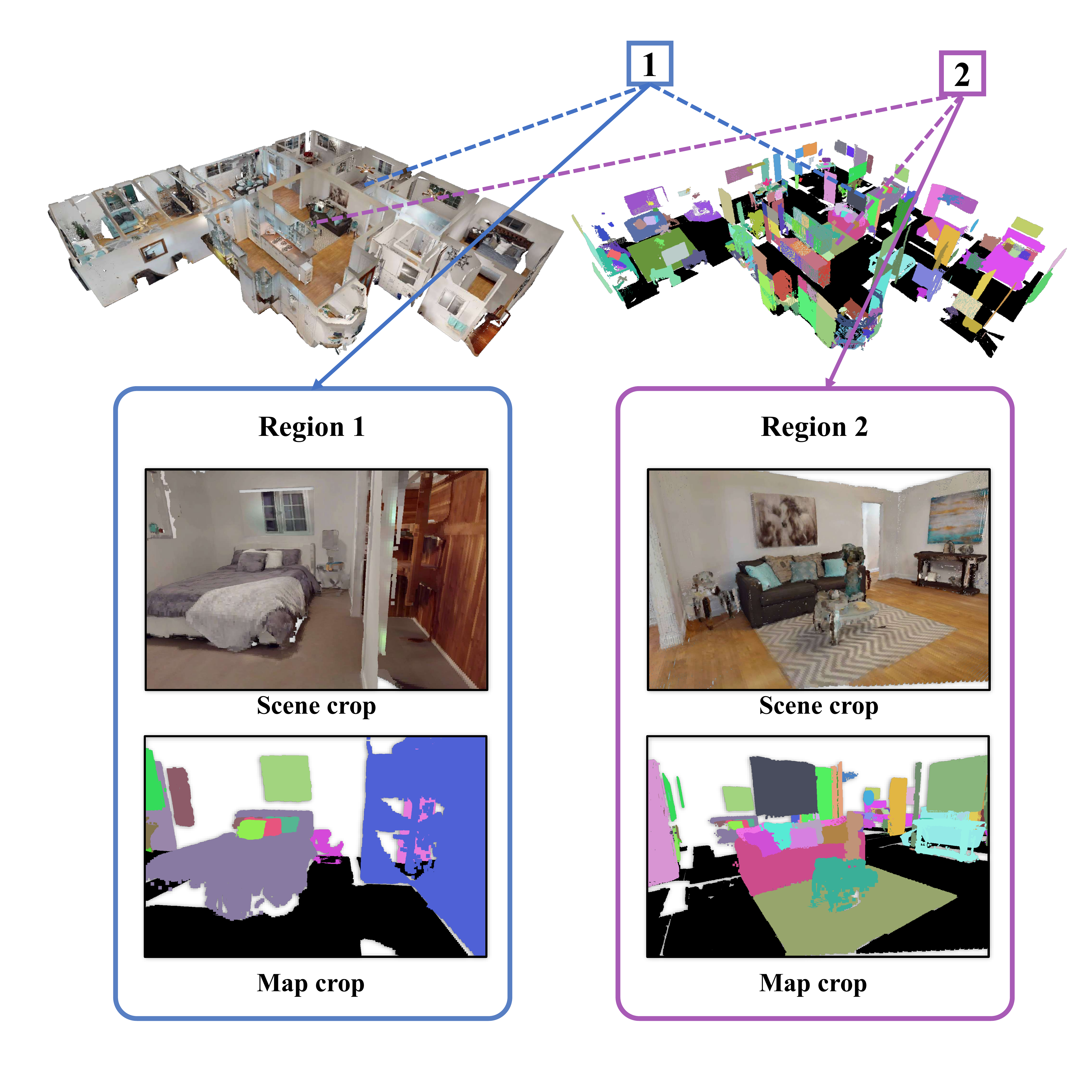}
    \caption{
    Qualitative visualization of object-level mapping in a large HM3D scene.
    The top row shows the reconstructed scene context and the predicted object-level map.
    Colored callouts indicate representative local regions, with corresponding scene crops and map crops shown below.
    }
    \label{fig_hm3d_large_scene}
\end{figure}

We provide an additional qualitative visualization on HM3D to illustrate object-level mapping in a large indoor scene. 
Fig.~\ref{fig_hm3d_large_scene} shows the reconstructed scene context, the predicted object-level map, and two representative local regions. 
The scene context view is used as a spatial reference for interpreting the predicted map, rather than as a pixel-level ground-truth comparison. 
For each highlighted region, we show a scene crop together with the corresponding map crop. 
The scene crop provides visual and spatial context, while the map crop shows the predicted object-level representation in the same local area. 
This visualization offers a qualitative view of the constructed map structure and illustrates representative local predictions in a larger HM3D environment.

\paragraph{Real-world qualitative visualization.}

We further conduct a preliminary qualitative evaluation on two real-world scenes from Holo360D, as shown in Fig.~\ref{fig:real_world_medium}. With only four sparse ERP observations per scene, the resulting RGB maps preserve the main scene structure, while the semantic maps separate most salient object instances across views. The interior-view insets provide a more direct view of the reconstructed scene content and its object-level decomposition. These results provide initial evidence that the proposed ERP-aware construction and two-stage association remain applicable beyond synthetic benchmarks. Meanwhile, the real-world results also expose limitations of the current pipeline: depth discontinuities and mask inaccuracies around object boundaries may introduce boundary leakage during 2D-to-3D lifting, while errors from the 2D proposal and semantic front end can propagate to subsequent cross-view association and map updates, resulting in fragmented instances or imprecise object boundaries. Improving robustness to these upstream errors remains an important direction for future work.

\subsection{Additional Discussion}
\paragraph{Limitations and broader impacts.}
Sparse panoramic object-level mapping may support indoor semantic mapping, embodied navigation, and 3D scene understanding with fewer observations. However, the current framework still depends on the quality of 2D proposals and may produce incomplete objects, spurious insertions, or semantic misidentification in complex scenes. Such errors could affect downstream embodied tasks that rely on the constructed map, especially when object-level predictions are used for navigation, interaction, or language-conditioned decision making. In addition, real-world indoor mapping may involve privacy-sensitive environments. Practical deployment should therefore avoid collecting, storing, or releasing object-level maps of private spaces without appropriate authorization.

\end{document}